\documentclass[10pt,twocolumn,letterpaper]{article}

\usepackage[pagenumbers]{cvpr} 

\usepackage{microtype}
\usepackage{bm}
\usepackage{array}
\usepackage{longtable}
\usepackage{multirow}
\usepackage{float}
\usepackage{placeins}

\newcommand{\method}{SensiTeX}
\newcommand{\eref}[1]{Eq.~(\ref{#1})}
\newcommand{\fref}[1]{Fig.~\ref{#1}}
\newcommand{\tref}[1]{Tab.~\ref{#1}}
\newcommand{\sref}[1]{Sec.~\ref{#1}}

\newlength{\restabinputw}
\newlength{\restabsnew}
\newlength{\restabfinew}
\newlength{\restabrenderw}
\newlength{\restabcompw}
\newlength{\restabvalw}
\newlength{\restabvalwidew}
\newlength{\restabchgw}
\newlength{\restabchgwidew}
\newlength{\restabchgnarroww}
\newlength{\restabthinw}
\newlength{\restabgap}
\newcommand{\restabsign}[1]{\ifx-#1\textminus\else#1\fi}
\newcolumntype{M}{%
w{r}{\restabvalw}@{\,}w{l}{\restabchgw}%
w{r}{\restabvalw}@{\,}w{l}{\restabchgwidew}%
w{r}{\restabvalwidew}@{\,}w{l}{\restabchgw}%
w{r}{\restabvalw}@{\,}w{l}{\restabchgw}%
w{r}{\restabvalwidew}@{\,}w{l}{\restabchgw}%
w{r}{\restabvalw}@{\,}w{l}{\restabchgnarroww}}
\AtBeginDocument{%
    \settowidth{\restabinputw}{\footnotesize baseline}%
    \settowidth{\restabsnew}{\footnotesize SNE}%
    \settowidth{\restabfinew}{\footnotesize Fine stage}%
    \settowidth{\restabrenderw}{\footnotesize Renderer State}%
    \settowidth{\restabvalw}{\footnotesize 0.0000}%
    \settowidth{\restabvalwidew}{\footnotesize 0.00000}%
    \settowidth{\restabchgw}{\scriptsize (+00.00\%)}%
    \settowidth{\restabchgwidew}{\scriptsize (+000.00\%)}%
    \settowidth{\restabchgnarroww}{\scriptsize (\textminus0.00\%)}%
    \settowidth{\restabthinw}{\footnotesize\,}%
    \setlength{\restabgap}{\dimexpr(\textwidth%
        -\restabinputw-\restabsnew-\restabfinew-\restabrenderw%
        -4\restabvalw-2\restabvalwidew%
        -4\restabchgw-\restabchgwidew-\restabchgnarroww%
        -6\restabthinw)/9\relax}%
    \setlength{\restabcompw}{\dimexpr\restabsnew+\restabfinew+\restabrenderw+2\restabgap\relax}%
}

\AtBeginDocument{%

    \setlength{\textfloatsep}{3pt minus 1pt}
    \setlength{\intextsep}{3pt minus 1pt}
    \setlength{\floatsep}{1pt minus 1pt}

    \setlength{\dbltextfloatsep}{3pt minus 1pt}
    \setlength{\dblfloatsep}{1pt minus 1pt}

    \captionsetup[figure]{skip=1pt}
    \captionsetup[table]{skip=1pt}

    \setlength{\abovedisplayskip}{3pt minus 1pt}
    \setlength{\belowdisplayskip}{3pt minus 1pt}
    \setlength{\abovedisplayshortskip}{1pt minus 1pt}
    \setlength{\belowdisplayshortskip}{2pt minus 1pt}

    \setlength{\jot}{2pt}

    \setcounter{dbltopnumber}{5}

}

\definecolor{cvprblue}{rgb}{0.21,0.49,0.74}
\usepackage[pagebackref,breaklinks,colorlinks,allcolors=cvprblue]{hyperref}

\def\confName{CVPR}
\def\confYear{2027}

\title{\method{}: Sensitivity-Guided Recovery of Temperature, Emissivity, and Texture\\ from Thermal Hyperspectral Images\thanks{Code and model weights will be made publicly available. This manuscript has been submitted for peer review.}}
\author{
Jiale Lin\textsuperscript{1}, Jiashuo Chen\textsuperscript{1},
Bingxuan Song\textsuperscript{1}, Xin Yuan\textsuperscript{1,\(\dagger\)},
and Fanglin Bao\textsuperscript{2,\(\dagger\)}\\
{
\textsuperscript{1}School of Engineering, Westlake University\quad
\textsuperscript{2}School of Science, Westlake University}
}

\input{crossrefs}

\begin{document}
\addtocontents{toc}{\protect\setcounter{tocdepth}{-1}}
\maketitle
\iftoggle{cvprfinal}{%
    \begingroup
    \renewcommand{\thefootnote}{\(\dagger\)}
    \footnotetext{
        Corresponding authors: Xin Yuan (xylab@westlake.edu.cn)
        and Fanglin Bao (baofanglin@westlake.edu.cn).
    }
    \endgroup
}{}
\begin{abstract}
    Thermal imaging enables passive perception day and night, yet observed radiance entangles temperature-emissivity-texture (TeX) fields, obscuring the rich physical information it carries. Existing model-based TeX recovery methods rely on manual spectral priors and auxiliary environmental measurements, while learning-based methods fail to fully exploit the underlying physics, limiting their recovery to indirect emissivity estimates under constrained spectral sampling. To address these challenges, we introduce \method{}, a sensitivity-guided, three-stage framework that integrates analytic estimation with learned priors. By using the thermal rendering model to estimate the scene-shared environmental source spectra and conditioning learned refinement on the radiative quantities governing TeX sensitivities, \method{} enables the first recovery of absolute TeX fields from a single thermal hyperspectral image (HSI). Motivated by local band interaction physics and emissivity smoothness, we introduce the Spectral Neighborhood Encoder (SNE), which aggregates neighboring spectral features using measured wavelength positions, enabling the same model to process varying band counts and wavelength grids. Experiments on real and simulated datasets demonstrate state-of-the-art joint TeX recovery, robustness to varying spectral sampling, and efficient inference. Additional qualitative results illustrate direct transfer across imaging systems to unseen objects.
\end{abstract}

\suppressfloats[t]
\begin{figure}[t]
    \centering
    \includegraphics[width=\columnwidth]{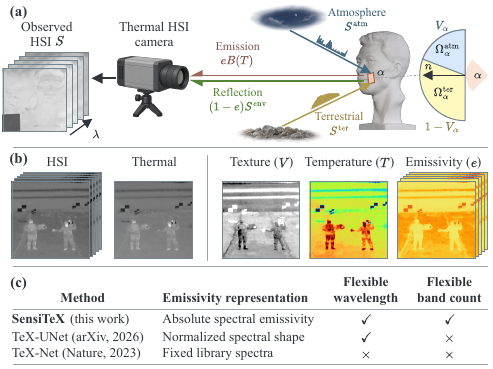}
    \caption{(a) Principle of the TeX representation. At each surface pixel
    \(\alpha\), radiometric texture \(V_\alpha\) mixes atmospheric and terrestrial
    source spectra \(S^{\mathrm{atm}}\) and \(S^{\mathrm{ter}}\) from \(\Omega_\alpha^{\mathrm{atm}}\) and \(\Omega_\alpha^{\mathrm{ter}}\)
    to form environmental radiation \(S_{\alpha}^{\mathrm{env}}\).
    The camera records the sum of target emission
    \(e_{\alpha}B(T_\alpha)\) and environmental reflection
    \((1-e_{\alpha})S_{\alpha}^{\mathrm{env}}\).
    (b) Target self-emission superimposed on environmental reflection obscures reflected scene structure, giving rise to ghosting in the thermal image and HSI. The TeX representation reveals this structure as radiometric texture while recovering the underlying temperature and spectral emissivity.
    (c) Comparison of \method{}
    and the existing TeX methods, TeX-UNet~\cite{dai2026tex1500pairedrealworldlwir}
    and TeX-Net~\cite{Bao_2023}.}
    \label{fig:physics-task}
\end{figure}

\section{Introduction}
\label{sec:introduction}

Thermal imaging enables passive perception day and night, supporting applications such as autonomous driving~\cite{Bao_2023,Yellin_2024_WACV,Shin_2023_CVPR,Hwang_2015_CVPR} and nighttime monitoring~\cite{Yang_2025_CVPR,Liu_2018_CVPRW,Son_2026_WACV}. Thermal hyperspectral images (HSIs)~\cite{Manolakis_2019} capture wavelength-resolved thermal radiance that contains rich information about target properties and scene structure~\cite{Nagase_2022_CVPR,Dorken_Gallastegi_2025}. However, these measurements mix target self-emission
with environmental reflection~\cite{Narayanan_2026_CVPR}. Their superposition obscures textures, giving rise to the ghosting effect~\cite{Bao_2023,Bao_2024}, and complicates the interpretation of temperature
and material properties~\cite{J_rgensen_2022,Christensen_2000}.

The temperature--emissivity--texture (TeX) representation characterizes this mixed radiance through three physical fields: temperature \(T\), spectral emissivity \(e\), and radiometric texture \(V\)~\cite{Bao_2023} (\fref{fig:physics-task}b). Among these variables, \(V\)
serves as a pixelwise environmental mixing weight, encoding how local
geometry and the surface's angular reflection response modulate reflected
radiance (\fref{fig:physics-task}a), hence the name texture. Recovering these fields overcomes the longstanding problem of textureless thermal images and enables physically interpretable scene perception.

However, recovering these physically meaningful fields from observed radiance remains inherently underconstrained. At the pixel level, different combinations of temperature, emissivity, and texture can produce the same radiance spectrum, resulting in TeX degeneracy~\cite{Bao_2023}. At the scene level, separating the reflected component additionally requires knowledge of the environmental source spectra shared across the scene. To address these ambiguities, model-based methods such as HADAR-SGD~\cite{Bao_2023} and SLOT~\cite{xu2026universalcomputationalthermalimaging} rely on manual emissivity priors, externally measured environmental source spectra, and costly iterative optimization. Learning-based methods such as TeX-Net~\cite{Bao_2023} and TeX-UNet~\cite{dai2026tex1500pairedrealworldlwir} enable direct inference but remain constrained by spectral sampling layouts. Moreover, their limited integration of thermal rendering physics constrains joint TeX recovery, particularly bandwise emissivity recovery. They therefore predict material labels or normalized spectral shapes as proxies for absolute emissivity spectra (\fref{fig:physics-task}c).

To address these challenges, we introduce \textbf{Sensi}tivity-guided \textbf{TeX} recovery (\method{}), the first method to recover temperature, absolute spectral emissivity, and texture (TeX) from a single thermal hyperspectral image. Our analysis of the thermal rendering model identifies the radiative quantities governing TeX degeneracy and exploits the scene-wide sharing of environmental source spectra. These insights motivate a three-stage framework that integrates analytic environment estimation with learned priors. A coarse stage first predicts the TeX fields, enabling the environment estimation stage to fit shared environmental spectra and construct a Renderer State that explicitly encodes the quantities governing radiative sensitivities. Guided by this state, the fine stage jointly refines the three fields. The framework further exploits local band interaction physics and emissivity smoothness~\cite{wang2011linear,mcelhinney2022spline} through a Spectral Neighborhood Encoder (SNE). Using measured wavelengths to modulate neighboring band interactions, SNE supports varying band counts and wavelength grids with the same model.

Our main contributions are summarized as follows:

\begin{itemize}
    \renewcommand{\labelitemi}{\textbullet}

    \item We propose \method{}, the first to recover absolute TeX fields from a single thermal HSI. It directly predicts spectral emissivity instead of normalized values or material labels and does not require auxiliary measurements.

    \item We develop a sensitivity-guided, three-stage TeX recovery framework that integrates analytic environment estimation with learned priors. A physically motivated Renderer State constructed by the environment estimation stage explicitly encodes the radiative quantities governing local TeX sensitivities to guide joint refinement.

    \item We equip this framework with SNE, which integrates wavelength-aware local aggregation and global context. This design enables the model to robustly process varying band counts and wavelength grids.

    \item We conduct extensive evaluations on real and simulated datasets, complemented by comparisons with blackbody measurements and the ECOSTRESS spectral library~\cite{Baldridge_2009,Meerdink_2019}, demonstrating superior TeX recovery. Band removal tests demonstrate robustness to varying spectral sampling, while direct transfer from pushbroom to Fourier-transform infrared (FTIR) acquisitions featuring unseen objects shows generalization across cameras and materials. Ablation studies validate the key design choices, while model compression improves inference efficiency.

\end{itemize}

\begin{figure*}[!t]
    \centering
    \includegraphics[width=\textwidth]{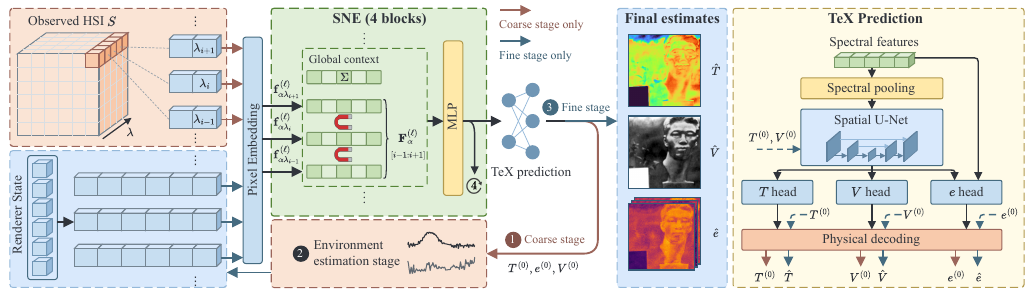}
    \caption{\textbf{\method{} architecture.}
        The coarse stage (warm red line) predicts coarse TeX fields from the observed HSI.
        The environment estimation stage fits shared environmental spectra and constructs
        a Renderer State for the fine stage (blue line).
        Both learned stages use four SNE blocks.
        The right panel expands the TeX prediction architecture, where dashed blue
        arrows supply the coarse estimates to the fine stage.}
    \label{fig:overview}
\end{figure*}

\section{Related Work}
\label{sec:related-work}

\noindent\textbf{Model-based thermal inversion:}
Model-based approaches recover physical scene properties by fitting thermal image formation models under explicit assumptions~\cite{Ru_2023_RSE}. Early work largely focused on temperature--emissivity separation (TES) in remote sensing, where environmental reflection is typically modeled as atmospheric downwelling radiance. Combined with other priors and atmospheric correction~\cite{Young_2002}, this simplified formulation enables temperature and emissivity retrieval without explicitly recovering radiometric texture~\cite{Kahle_1992,Kealy_1993,Gillespie_1998,borel1998surface,Jie_Cheng_2010,wan1997physics,wang2011linear,berrett2014bayesian,ren2022hybrid}. For ground-based thermal imaging, environmental reflection also includes radiation from the surroundings. Gao et al.~\cite{Gao_2021_RS} measured environmental radiance using a reference reflector and incorporated it into a thermal radiative transfer model for TES. Dual-band thermal videography further exploits spectral and temporal information to separate emission and reflection~\cite{Narayanan_2026_CVPR}.

Recently, HADAR~\cite{Bao_2023} introduced the TeX representation for ground-based thermal HSIs and employed HADAR-SGD to recover these fields using a prescribed material library. SLOT~\cite{xu2026universalcomputationalthermalimaging} further advances TeX inversion by replacing the material-library constraint with spectral smoothness priors on emissivity. Nevertheless, both methods require supplied environmental source spectra and computationally expensive scene-specific optimization. Overall, existing model-based approaches either recover only a subset of the physical fields governing thermal image rendering or rely on simplifying assumptions, prescribed priors, auxiliary observations, or iterative optimization, limiting physical interpretability, practical applicability, and computational efficiency.

\noindent\textbf{Learning-based thermal inversion:}
Learning-based approaches leverage data-driven priors to recover physical properties from thermal observations~\cite{Kim_2018_FTIR,Ye_2022_LSTMCNN}, increasingly integrating imaging physics to guide inference. Tempelman et al.~\cite{Tempelman_2025} employ physics-conditioned variational inference to retrieve probabilistic emissivity spectra using estimated atmospheric and background radiation. Beyond spectral inversion, PID~\cite{Mao_2026_PID} incorporates thermal physics into infrared image generation, while MVR-MoE~\cite{Li_2026_MVRMoE} predicts physically constrained TeX maps from infrared and visible images. PhysIR-Splat~\cite{Gao_2026_CVPR} further embeds thermal radiative transfer into 3D Gaussian reconstruction. More directly related to TeX recovery, TeX-Net~\cite{Bao_2023} predicts emissivity through predefined material spectra with fixed spectral inputs, whereas TeX-UNet~\cite{dai2026tex1500pairedrealworldlwir} adopts wavelength-aware inputs but predicts normalized emissivity shapes from a fixed number of bands (\fref{fig:physics-task}c). Despite these advances, existing learning-based TeX methods neither directly predict absolute spectral emissivity nor support flexible spectral sampling across varying wavelength positions and band counts of HSIs.

\section{Preliminaries}
\label{sec:lwir-hsi-formation-and-tex-ambiguity}
\subsection{Thermal rendering model}
\label{sec:lwir-hsi-formation}

Let \(S\in\mathbb R^{H\times W\times B}\) be a thermal HSI sampled at
\(\mathcal I=\{\lambda_1,\ldots,\lambda_B\}\), with
\(\lambda_1<\cdots<\lambda_B\). We consider a passive, opaque, reciprocal
surface element \(\alpha\) in local thermodynamic equilibrium at temperature
\(T_\alpha\), viewed from a fixed direction.
Under the propagation and narrow-band
approximations derived in
Appendix~\ref{app:derivation-of-the-thermal-rendering-model},
the thermal rendering model~\cite{Bao_2023,Nicodemus_1965} is
\begin{equation}
    S_{\alpha\lambda}
    =e_{\alpha\lambda}B_\lambda(T_\alpha)
    +(1-e_{\alpha\lambda})S^{\mathrm{env}}_{\alpha\lambda}.
    \label{eq:tex-image}
\end{equation}

\noindent\textbf{Emission.}
Here, \(B_\lambda(T)\) is
the Planck radiance, and \(T_\alpha\) is temperature.
The directional spectral emissivity \(e_{\alpha\lambda}\in[0,1]\) is the
ratio of the radiance emitted by the target to that of a blackbody at the
same temperature for this fixed direction.

\noindent\textbf{Reflection.}
Let \(\mathbf n_\alpha\) be the outward surface normal,
\(\Omega_\alpha^+\) the exterior hemisphere, \(f_{r,\alpha\lambda}\) the
spectral BRDF~\cite{nicodemus1977geometrical}, and \(S^{\mathrm{inc}}_{\alpha\lambda}(\omega_i)\) the
radiance incident from direction \(\omega_i\). The environmental
radiance is the angular average
\begin{equation}
    \begin{aligned}
        S^{\mathrm{env}}_{\alpha\lambda}
         & =\textstyle \int_{\Omega_\alpha^+}\psi_{\alpha\lambda}(\omega_i)
        S^{\mathrm{inc}}_{\alpha\lambda}(\omega_i)\,\mathrm d\omega_i,                      \\
        \psi_{\alpha\lambda}(\omega_i)
         & =\textstyle\frac{f_{r,\alpha\lambda}(\omega_i)\,(\mathbf n_\alpha\cdot\omega_i)}
        {1-e_{\alpha\lambda}}.
    \end{aligned}
    \label{eq:effective-environment}
\end{equation}
By Kirchhoff's law, the reflected radiance is \((1-e_{\alpha\lambda})S^{\mathrm{env}}_{\alpha\lambda}\).

\noindent\textbf{Radiometric texture.}
The two-source approximation~\cite{Bao_2023,xu2026universalcomputationalthermalimaging}
divides \(\Omega_\alpha^+\) into atmospheric and terrestrial regions,
\(\Omega^{\mathrm{atm}}_\alpha\) and \(\Omega^{\mathrm{ter}}_\alpha\), which
emit source spectra \(S^{\mathrm{atm}}_\lambda\) and
\(S^{\mathrm{ter}}_\lambda\) shared across the scene  (\fref{fig:physics-task}a).
The radiometric texture is the weight of atmospheric directions,
\begin{equation}
    \textstyle
    V_\alpha=\int_{\Omega^{\mathrm{atm}}_\alpha}
    \psi_{\alpha\lambda}(\omega_i)\,\mathrm d\omega_i\in[0,1],
    \label{eq:texture}
\end{equation}
which we take to be approximately independent of wavelength. Substituting
the two sources into \eref{eq:effective-environment} gives
\begin{equation}
    S^{\mathrm{env}}_{\alpha\lambda}
    =V_\alpha S^{\mathrm{atm}}_\lambda
    +(1-V_\alpha)S^{\mathrm{ter}}_\lambda .
    \label{eq:environment-family}
\end{equation}
In general, \(V_\alpha\) depends on local geometry and on the angular
reflection response of the material.

For a Lambertian surface, \eref{eq:texture} reduces to
\begin{equation}
    \textstyle
    V_\alpha=\frac1\pi\int_{\Omega^{\mathrm{atm}}_\alpha}
    (\mathbf n_\alpha\cdot\omega_i)\,\mathrm d\omega_i ,
    \label{eq:lambertian-texture}
\end{equation}
which is
determined entirely by the geometry.
Appendix~\ref{app:two-source-environment-model-and-radiometric-texture}
gives the full derivation.

\subsection{TeX degeneracy}
\label{sec:local-ambiguity-and-scene-information}

Recovering TeX from a single HSI is an underdetermined problem. Even with fixed environmental source spectra, each pixel has \(B+2\) unknowns, comprising temperature, radiometric texture, and \(B\) bandwise emissivities, but only \(B\) radiance measurements. Consequently, different TeX configurations can produce the same radiance spectrum, giving rise to TeX degeneracy.

To examine how this degeneracy depends on the radiative state, we analyze the local sensitivities of the thermal rendering model. Defining the variation spectrum as \(S^{\mathrm{var}}_\lambda = S^{\mathrm{atm}}_\lambda-S^{\mathrm{ter}}_\lambda\), we linearize the model at pixel \(\alpha\) with the environmental source spectra fixed:

\begin{equation}
    \begin{aligned}
        \delta\boldsymbol S_\alpha
        ={} & (\boldsymbol e_\alpha\odot
        \partial_T\boldsymbol B_\alpha)\,\delta T_\alpha
        +\operatorname{diag}
        (\boldsymbol B_\alpha-\boldsymbol S^{\mathrm{env}}_\alpha)
        \,\delta\boldsymbol e_\alpha                \\
            & +[(\boldsymbol1-\boldsymbol e_\alpha)
        \odot\boldsymbol S^{\mathrm{var}}]\,\delta V_\alpha .
    \end{aligned}
    \label{eq:local-jacobian}
\end{equation}
This relation reveals the sensitivities underlying TeX degeneracy. Emissivity becomes less influential when the Planck and environmental radiances are close, while radiometric texture has little effect when reflection or the variation spectrum is weak. These sensitivities motivate learned priors and identify the quantities used to construct the Renderer State for fine-stage refinement. Appendix~\ref{app:local-ambiguity-and-radiative-sensitivity} gives the full analysis.

\section{Method}
\label{sec:method}

Motivated by the thermal rendering model and TeX degeneracy analysis, we propose \method{}, a three-stage framework that integrates analytic environment estimation with learned priors (\fref{fig:overview}). Given an HSI \(S\) sampled at wavelengths \(\mathcal I\), \method{} recovers the TeX fields through
\begin{equation}
    (\widehat T,\widehat e, \widehat V)
    =\mathcal F_\theta(S,\mathcal I),
    \qquad
    \theta=\{\theta^{\mathrm{coarse}},\theta^{\mathrm{fine}}\}.
    \label{eq:inverse}
\end{equation}
The coarse stage first assembles full-image TeX estimates from local predictions. The environment estimation stage then fits the scene-shared environmental source spectra and constructs a Renderer State that encodes the radiative quantities governing local TeX sensitivities to guide the fine-stage refinement. Both learned stages (coarse and fine) combine SNE-based spectral encoding with spatial U-Net processing.

\subsection{Coarse stage}
\label{sec:coarse-stage}
The coarse stage provides coarse TeX estimates for subsequent environment
estimation and the fine stage.
At each pixel and wavelength, the Pixel Embedding of the coarse stage maps the
normalized radiance--wavelength pair to a feature vector. SNE
(\sref{sec:spectral-neighborhood-encoder}) combines these vectors using the measured wavelength
geometry, and spectral pooling produces a pixel descriptor for a spatial
U-Net~\cite{ronneberger2015unet}. Temperature and texture heads use the
spatial features, while the emissivity head combines spatial and bandwise
spectral features. The heads predict latent TeX coordinates, which are
decoded into the coarse physical fields \(T^{(0)},e^{(0)},V^{(0)}\).
Appendix~\ref{app:network-architecture} describes the pixel embedding, spatial network,
and physical decoding.

\subsection{Environment estimation stage}
\label{sec:environment-estimator}
The environment estimation stage analytically fits the shared environmental source
spectra to provide scene-wide information for TeX recovery.
Following the analysis of TeX degeneracy, it constructs a Renderer State that allows the fine stage to condition
its corrections on the emission, reflection, and radiance residual of the
coarse estimates.

Subtracting the estimated target emission leaves the radiance to be
explained by environmental reflection. With the coarse-stage emissivity and
texture fixed, all pixels jointly constrain the two shared environmental
spectra through a linear least-squares fit~\cite{Golub_2012}.
Let
\(\boldsymbol a_\alpha=\boldsymbol1-\boldsymbol e_\alpha^{(0)}\) denote the
coarse-stage reflectance and
\(\boldsymbol d_\alpha=\boldsymbol S_\alpha-
\boldsymbol e_\alpha^{(0)}\odot\boldsymbol B(T_\alpha^{(0)})\) the emission-subtracted radiance. To account for uneven wavelength spacing,
we employ the finite element method (FEM) mass matrix~\cite{Brenner_2008}:
\begin{equation}
    \textstyle
    M_{ij}^{\mathrm{int}}
    =\frac{1}{\lambda_B-\lambda_1}
    \int_{\lambda_1}^{\lambda_B}\phi_i(\lambda)\phi_j(\lambda)\,\mathrm d\lambda.
    \label{eq:int-matrix}
\end{equation}
Here, \(\phi_i\) are piecewise-linear basis functions on the measured grid,
with \(\phi_i(\lambda_j)=\delta_{ij}\), and the induced squared norm is
\(\|\boldsymbol r\|_{\mathbf M^{\mathrm{int}}}^{2}
=\boldsymbol r^{\mathsf T}\mathbf M^{\mathrm{int}}\boldsymbol r\).
We use the integrated squared reflectance to center the coarse-stage texture:
\begin{equation}
    \textstyle
    \bar V=
    \frac{\sum_\alpha
    \|\boldsymbol a_\alpha\|_{\mathbf M^{\mathrm{int}}}^{2}
    V_\alpha^{(0)}}
    {\sum_\alpha
    \|\boldsymbol a_\alpha\|_{\mathbf M^{\mathrm{int}}}^{2}},
    \qquad
    c_\alpha=V_\alpha^{(0)}-\bar V .
    \label{eq:texture-center}
\end{equation}
Pixels with larger reflectance receive greater weight,
consistent with the stronger influence of environmental radiance
on their observations in \eref{eq:tex-image}.
Defining the baseline spectrum
\(S^{\mathrm{base}}_\lambda
=S^{\mathrm{ter}}_\lambda+\bar V S^{\mathrm{var}}_\lambda\),
we express Eq.~\eqref{eq:environment-family} in centered form as
\(S^{\mathrm{env}}_{\alpha\lambda}
=S^{\mathrm{base}}_\lambda+(V_\alpha-\bar V)S^{\mathrm{var}}_\lambda\).
We estimate the shared baseline and variation spectra by solving
\begin{equation}
    \min_{\boldsymbol S^{\mathrm{base}},
        \boldsymbol S^{\mathrm{var}}}\;
    \textstyle\frac1{HW}\sum_\alpha
    \big\|\boldsymbol d_\alpha
    -\boldsymbol a_\alpha\odot
    [\boldsymbol S^{\mathrm{base}}
        +c_\alpha\boldsymbol S^{\mathrm{var}}]
    \big\|_{\mathbf M^{\mathrm{int}}}^{2}.
    \label{eq:env-fit}
\end{equation}
\fref{fig:environment-spectra} compares fitted spectra with the
references described in Appendix~\ref{app:reference-data-and-ftir-evaluation}.
Appendix~\ref{app:analytic-environment-estimation} gives the derivation.

\begin{figure}[htbp]
    \centering
    \includegraphics[width=\columnwidth]{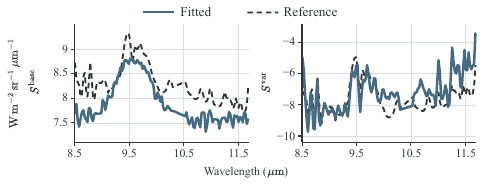}
    \caption{\textbf{Estimated environmental spectra.}
        Fitted baseline and variation spectra for a test scene.}
    \label{fig:environment-spectra}
\end{figure}

Using the fitted environment and coarse TeX fields, we construct a
Renderer State at each pixel and wavelength:
\begin{equation}
    \mathbf f_{\alpha\lambda}^{\mathrm{state},(0)}
    =
    \bigl[
        \widetilde e_{\alpha\lambda}^{(0)},\,
        \widetilde B_\lambda(T_\alpha^{(0)}),\,
        \widetilde S_{\alpha\lambda}^{\mathrm{env},(0)},\,
        \widetilde\Delta_{\alpha\lambda}^{(0)},\,
        \widetilde S_\lambda^{\mathrm{var}},\,
        \widetilde\lambda
        \bigr]^{\mathsf T}.
    \label{eq:renderer-state}
\end{equation}
Tildes denote the fixed physical normalizations in
Appendix~\ref{app:normalization-and-renderer-state}. Emissivity, Planck radiance, environmental radiance, and the variation
spectrum provide the quantities governing the local sensitivities in
\eref{eq:local-jacobian}, while wavelength identifies the spectral sampling. The residual is the difference
between the observed radiance and the radiance rendered from the coarse
TeX fields, giving
\begin{equation}
    \widetilde S_{\alpha\lambda}
    =e_{\alpha\lambda}^{(0)}
    \widetilde B_\lambda(T_\alpha^{(0)})
    +(1-e_{\alpha\lambda}^{(0)})
    \widetilde S_{\alpha\lambda}^{\mathrm{env},(0)}
    +\widetilde\Delta_{\alpha\lambda}^{(0)}.
    \label{eq:state-identity}
\end{equation}

\subsection{Fine stage}
\label{sec:fine-stage}

The fine stage applies Pixel Embedding and SNE to the Renderer State in
Eq.~\eqref{eq:renderer-state} and pools the spectral features. It then
concatenates the pooled descriptor with the
normalized coarse-stage temperature \(\widetilde T_\alpha^{(0)}\) and texture
\(\widetilde V_\alpha^{(0)}\) before spatial inference. Its three heads predict corrections that are bounded and added to the coarse-stage
latent coordinates before physical decoding (Appendix~\ref{app:prediction-heads-and-physical-decoding}).

\subsection{Spectral Neighborhood Encoder (SNE)}
\label{sec:spectral-neighborhood-encoder}

In the thermal rendering model, temperature and radiometric texture are shared across spectral bands, while Planck radiance and emissivity vary smoothly with wavelength~\cite{wang2011linear,mcelhinney2022spline}. SNE incorporates these physical relationships through wavelength-aware local aggregation, global spectral context, and shared bandwise feature updates. As illustrated in \fref{fig:overview}, each learned stage employs four SNE blocks. For pixel \(\alpha\), block \(\ell\) takes a spectral feature matrix \(\mathbf F_\alpha^{(\ell)}\), whose rows \(\mathbf f_{\alpha\lambda_i}^{(\ell)}\) correspond to the measured wavelength samples.

For local aggregation, each band interacts with its preceding and following samples, with their contributions modulated by wavelength distances. Let \(\overline{\Delta\lambda}=(\lambda_B-\lambda_1)/(B-1)\) denote the mean spectral spacing. The weight for the preceding sample is
\begin{equation}
    \textstyle
    w_{\lambda_i}^{\mathrm{left}}
    =\exp\!\left[
        -\frac{\lambda_i-\lambda_{i-1}}
        {\overline{\Delta\lambda}}
        \right],\qquad i>1,
    \label{eq:neighbor-weight}
\end{equation}
with an analogous weight for the following sample. This formulation emphasizes local band interactions and weakens them across large spectral gaps, consistent with spectral smoothness.

Since temperature and radiometric texture govern radiance across the entire spectrum, their recovery calls for information from all measured wavelengths. Each block therefore complements local aggregation with a global context vector obtained through wavelength-weighted pooling:
\begin{equation}
    \textstyle
    \mathbf c_\alpha^{(\ell)}
    =\sum_{i=1}^{B}w_{\lambda_i}^{\mathrm{int}}\,
    \widetilde{\mathbf f}_{\alpha \lambda_i}^{(\ell)},
    \qquad
    \mathbf w^{\mathrm{int}}=\mathbf M^{\mathrm{int}}\mathbf1.
    \label{eq:sne-global-context}
\end{equation}
Here, \(\widetilde{\mathbf f}_{\alpha\lambda_i}^{(\ell)}
=\operatorname{LN}(\mathbf f_{\alpha\lambda_i}^{(\ell)})\)~\cite{ba2016layernormalization}, and the FEM-derived integration weights account for nonuniform wavelength spacing. This aggregation represents the wavelength-integrated spectral context without overemphasizing densely sampled regions.

Finally, a residual MLP~\cite{he2016identity} fuses each band's feature with its weighted neighbors and the global context, followed by a second residual MLP for bandwise channel refinement. Since local aggregation involves only adjacent bands, global context is computed through weighted pooling, and feature updates are performed independently at each wavelength, the computational complexity of SNE scales linearly with the number of bands. Together with band-count-independent spectral pooling and emissivity decoding, these shared bandwise operations allow SNE to process varying band counts and wavelength positions with the same learned parameters. Appendix~\ref{app:spectral-neighborhood-encoder} provides the complete block equations.

\subsection{Training objectives}
\label{sec:learning}

We train \method{} sequentially, first optimizing the coarse stage and then the fine stage with the coarse stage fixed. Both stages receive supervised TeX losses, while fine-stage training additionally enforces radiance reconstruction.

For TeX supervision, the temperature, texture, and emissivity losses \(\mathcal L_T\), \(\mathcal L_{V,\mathrm{pix}}\), and \(\mathcal L_e\) apply the Charbonnier penalty \(\operatorname{Charb}(x)=\sqrt{x^2+10^{-6}}\)~\cite{Charbonnier_1997}, averaged over supervised pixels \(\Omega\). Emissivity errors are further weighted across wavelengths by \(w_{\lambda_i}^{\mathrm{int}}\). To preserve spatial texture, \(\mathcal L_{V,\mathrm{grad}}\) penalizes differences between predicted and reference horizontal and vertical gradients.

For radiance reconstruction, we render the fine-stage predictions through Eqs.~\eqref{eq:tex-image} and~\eqref{eq:environment-family}. Let \(\widetilde{\boldsymbol\Delta}_\alpha\) denote the normalized residual between observed and rendered radiance. The reconstruction loss is
\begin{equation}
    \mathcal L_S=\left\langle
    \sqrt{\|\widetilde{\boldsymbol\Delta}_\alpha\|_{\mathbf M^{\mathrm{int}}}^{2}
    +10^{-6}}
    \right\rangle_{\Omega},
    \label{eq:radiance-loss}
\end{equation}
where \(\langle\cdot\rangle_{\Omega}\) averages the per-pixel spectral penalties over supervised pixels.

The stage-wise training objectives combine these terms as follows:
\begin{equation}
    \begin{aligned}
        \mathcal L_V
         & =\tfrac{4\mathcal L_{V,\mathrm{pix}}+\mathcal L_{V,\mathrm{grad}}}{5},
        \quad
        \mathcal L^{\mathrm{sup}}
        =\tfrac{\mathcal L_T+\mathcal L_V+\mathcal L_e}{3},                       \\
        \mathcal L^{\mathrm{coarse}}
         & =\mathcal L^{\mathrm{sup}}(T^{(0)},V^{(0)},e^{(0)}),                   \\
        \mathcal L^{\mathrm{fine}}
         & =\mathcal L^{\mathrm{sup}}(\widehat T,\widehat V,\widehat e)
        +\mathcal L_S/20.
    \end{aligned}
    \label{eq:training-objectives}
\end{equation}
Appendix~\ref{app:training-objectives-and-protocol} details the loss normalizations, training procedure, and checkpoint selection.

\section{Experiments}
\label{sec:experiments}
\subsection{Experimental setting}
\label{sec:experimental-setting}

Our main benchmark pairs 1,674 thermal HSIs from the DARPA Invisible Headlights (IH) Dataset
~\cite{Yellin_2024_WACV} with TeX reference fields constructed using
SLOT~\cite{xu2026universalcomputationalthermalimaging}. We use 1,239 images
for training, 191 for validation, and 244 for testing.
For comparison, we retrain TeX-UNet~\cite{dai2026tex1500pairedrealworldlwir} using absolute spectral emissivity and
radiometric texture targets.

We further evaluate direct transfer on the simulated outdoor HADAR dataset~\cite{Bao_2023} with exact ground-truth temperature and spectral
emissivity. All methods use their DARPA IH-trained checkpoints.

Our in-house collection of FTIR HSIs supports cross-camera evaluation
and zero-shot generalization to new real scenes and materials. Nominal blackbody setpoints provide
an independent temperature reference, while
spectra from the ECOSTRESS spectral library \cite{Meerdink_2019,Baldridge_2009} provide references for evaluating emissivity predictions.

We report temperature MAE and MSE,
emissivity FEM-weighted MAE and SAM~\cite{Kruse_1993},
and texture MAE and SSIM~\cite{Zhou_Wang_2004}.
To ensure a fair comparison, all emissivity metrics are evaluated within
\(9\)--\(12\,\mu\mathrm m\). For spectral band removal comparisons, each prediction and its paired full spectral input baseline use the same retained bands within this range to compute metrics. Under contiguous band removal, the interval spanning the removed block is excluded so that it does not dominate the FEM weights.
Metrics are computed per image and then averaged with equal weight
across images. Appendix~\ref{app:evaluation-domains-and-metrics}
defines the evaluation protocol.

\begin{table*}[htbp]
    \centering
    \footnotesize
    \setlength{\tabcolsep}{2pt}
    \caption{Quantitative evaluation on the DARPA IH and HADAR datasets and blackbody captures.}
    \label{tab:benchmark}
    \begin{tabular*}{\textwidth}{@{\extracolsep{\fill}}lcccccccccccc@{}}
        \toprule
        \multirow{2}{*}{\textbf{Method}}
        & \multicolumn{6}{c}{\textbf{DARPA IH dataset}}
        & \multicolumn{4}{c}{\textbf{HADAR dataset}}
        & \multicolumn{2}{c}{\textbf{Blackbody}} \\
        \cmidrule(lr){2-7}\cmidrule(lr){8-11}\cmidrule(l){12-13}
        & \shortstack{\(T\) MAE\\(K) \(\downarrow\)}
        & \shortstack{\(T\) MSE\\(K\(^2\)) \(\downarrow\)}
        & \shortstack{\(e\) FEM-MAE\\\(\downarrow\)}
        & \shortstack{\(e\) SAM\\(\(^\circ\)) \(\downarrow\)}
        & \shortstack{\(V\) MAE\\\(\downarrow\)}
        & \shortstack{\(V\) SSIM\\\(\uparrow\)}
        & \shortstack{\(T\) MAE\\(K) \(\downarrow\)}
        & \shortstack{\(T\) MSE\\(K\(^2\)) \(\downarrow\)}
        & \shortstack{\(e\) FEM-MAE\\\(\downarrow\)}
        & \shortstack{\(e\) SAM\\(\(^\circ\)) \(\downarrow\)}
        & \shortstack{\(T\) MAE\\(K) \(\downarrow\)}
        & \shortstack{\(T\) MSE\\(K\(^2\)) \(\downarrow\)} \\
        \midrule
        \textbf{\method{}} & \textbf{0.5746} & \textbf{0.8880} & \textbf{0.01403} & \textbf{0.4383} & \textbf{0.08974} & \textbf{0.7202} & \textbf{1.4332} & \textbf{4.1512} & \textbf{0.05386} & \textbf{1.6348} & \textbf{0.2118} & \textbf{0.0667} \\
        TeX-UNet\cite{dai2026tex1500pairedrealworldlwir} & 3.9912 & 26.8648 & 0.01886 & 0.7211 & 0.14799 & \underline{0.7023} & 2.5097 & 11.2450 & \underline{0.05723} & 1.9999 & 7.0441 & 85.7544 \\
        TeX-Net\cite{Bao_2023} & \underline{0.9550} & \underline{1.6884} & \underline{0.01640} & \underline{0.6575} & \underline{0.11553} & 0.6411 & \underline{1.7559} & \underline{5.8527} & 0.05760 & \underline{1.7451} & \underline{1.4427} & \underline{3.7475} \\
        \bottomrule
    \end{tabular*}
\end{table*}

\begin{figure*}[htbp]
    \centering
    \includegraphics[width=\textwidth]{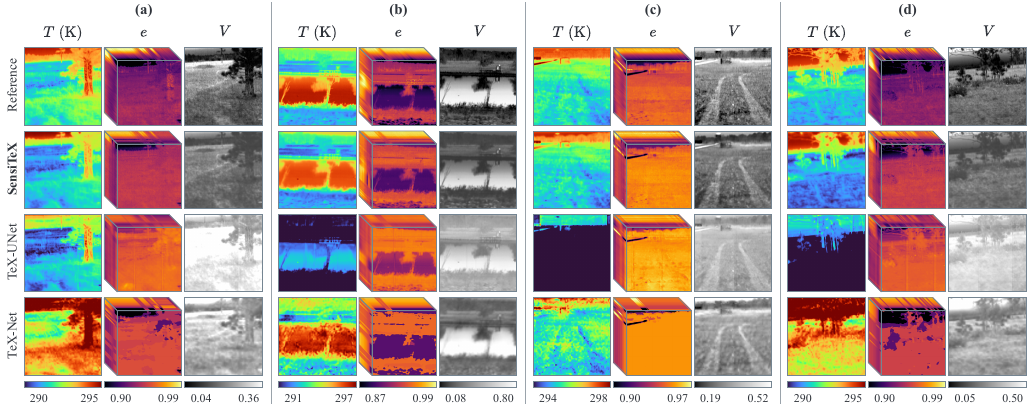}
    \caption{Qualitative comparison against state-of-the-art TeX recovery methods on the DARPA IH test set~\cite{Yellin_2024_WACV}.}
    \label{fig:qualitative-main}
\end{figure*}

\begin{figure*}[htbp]
    \centering
    \includegraphics[width=\textwidth]{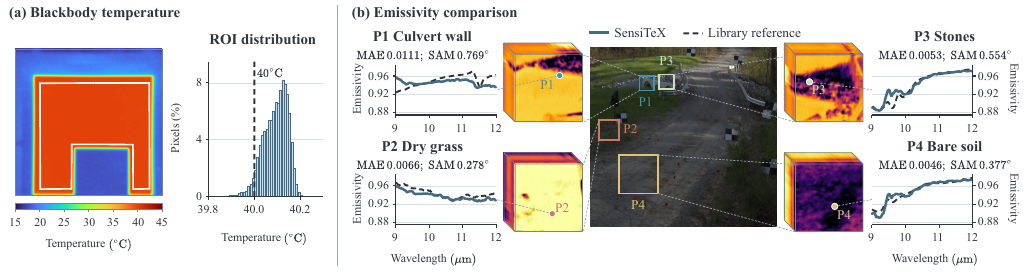}
    \caption{
        (a) Predicted temperature for a nominal \(40^\circ\mathrm C\) blackbody
        acquisition and the temperature distribution across all pixels in the outlined region of interest (ROI).
        (b) Predicted emissivity and corresponding ECOSTRESS spectral library~\cite{Meerdink_2019,Baldridge_2009} references.
    }
    \label{fig:physical-references}
\end{figure*}

\subsection{TeX recovery Accuracy}
\label{sec:accurate-tex-recovery}

On the DARPA IH test set~\cite{Yellin_2024_WACV}, \method{} outperforms both baselines across all six TeX metrics (\tref{tab:benchmark}, DARPA IH dataset). Compared with TeX-Net, it reduces temperature MAE by \(39.8\%\), emissivity FEM-MAE by \(14.5\%\), and texture MAE by \(22.3\%\). As shown in \fref{fig:qualitative-main}, \method{} recovers temperature and emissivity patterns consistent with the references~\cite{xu2026universalcomputationalthermalimaging}, while clearly preserving foreground--background structure in texture. Additional spatial difference maps and daytime and nighttime results are provided in Appendices~\ref{app:joint-recovery-differences} and~\ref{app:daytime-and-nighttime-scene-recovery}. On simulated HADAR data with exact ground-truth temperature and emissivity~\cite{Bao_2023}, \method{} also achieves the lowest mean errors across all four evaluated metrics (\tref{tab:benchmark}, HADAR dataset), with sharper texture recovery illustrated in \fref{fig:hadar-texture}. Appendix~\ref{app:transfer-to-outdoor-hadar-simulations} provides further details.

Beyond the SLOT-derived and simulated benchmarks, we validate absolute temperature recovery using six blackbody acquisitions at nominal setpoints of \(25^\circ\mathrm C\) and \(40^\circ\mathrm C\). \method{} achieves a temperature MAE of \(0.2118\) K and MSE of \(0.0667\) K\(^2\), outperforming both baselines (\tref{tab:benchmark}, Blackbody). In \fref{fig:physical-references}a, the predicted temperatures are tightly concentrated around the nominal \(40^\circ\mathrm C\) setpoint, demonstrating accurate absolute temperature recovery. Appendices~\ref{app:reference-data-and-ftir-evaluation} and~\ref{app:blackbody-capture-results} provide acquisition details and per-capture results.

To further assess the recovery of absolute, material-dependent emissivity, we compare \method{} predictions with spectra from the ECOSTRESS spectral library~\cite{Meerdink_2019,Baldridge_2009} (\fref{fig:physical-references}b). Across four materials (culvert wall, dry grass, stones, and bare soil), the predicted spectra closely match both the spectral shapes and amplitudes of the library references, achieving MAEs of \(0.0046\)--\(0.0111\). This agreement highlights \method{}'s ability to recover physically meaningful emissivity signatures without restricting predictions to predefined material spectra or normalized spectral shapes. Appendix~\ref{app:reference-data-and-ftir-evaluation} details the selected pixels and references.

\begin{table*}[!t]
    \centering
    \footnotesize
    \setlength{\tabcolsep}{0.5\restabgap}
    \definecolor{ablbetter}{RGB}{0,125,75}
    \definecolor{ablworse}{RGB}{190,40,40}
    \newcommand{\ablchange}[2]{{\scriptsize\textcolor{#1}{(\restabsign#2\%)}}}
    \caption{\textbf{Ablation studies on the DARPA IH test set.} Parentheses report changes relative to the full model in (a) and each variant's paired baseline in (b), which evaluates full spectral input predictions on the same retained wavelengths. Green and red indicate improvements and degradations, respectively. Paired baseline metrics are reported in \tref{tab:ablations-full}.}
    \label{tab:ablations}
    \begin{tabular}{@{}w{l}{\restabinputw}w{c}{\restabsnew}w{c}{\restabfinew}w{c}{\restabrenderw}M@{}}
        \toprule
        \multirow{2}{*}{\textbf{Input}} & \multicolumn{3}{c}{\textbf{Components}} & \multicolumn{12}{c@{}}{\textbf{Recovery metrics}} \\
        \cmidrule(lr){2-4}\cmidrule(l){5-16}
        & SNE & Fine stage & Renderer State
        & \multicolumn{2}{c}{\(T\) MAE (K) \(\downarrow\)}
        & \multicolumn{2}{c}{\(T\) MSE (K\(^2\)) \(\downarrow\)}
        & \multicolumn{2}{c}{\(e\) FEM-MAE \(\downarrow\)}
        & \multicolumn{2}{c}{\(e\) SAM (\(^\circ\)) \(\downarrow\)}
        & \multicolumn{2}{c}{\(V\) MAE \(\downarrow\)}
        & \multicolumn{2}{c@{}}{\(V\) SSIM \(\uparrow\)} \\
        \midrule
        \multicolumn{16}{@{}l}{\textbf{(a) Fine stage and Renderer State}} \\
        \multirow{3}{*}{Full}
        & \(\checkmark\) & \(\checkmark\) & \(\checkmark\) & \textbf{0.5746} & & \textbf{0.8880} & & \textbf{0.01403} & & \textbf{0.4383} & & \textbf{0.08974} & & \textbf{0.7202} & \\
        & \(\checkmark\) & \(\checkmark\) & \(\times\)
        & 0.8012 & \ablchange{ablworse}{+39.43} & 1.4628 & \ablchange{ablworse}{+64.74} & 0.01469 & \ablchange{ablworse}{+4.76} & 0.5316 & \ablchange{ablworse}{+21.27} & 0.09647 & \ablchange{ablworse}{+7.50} & 0.7081 & \ablchange{ablworse}{-1.68} \\
        & \(\checkmark\) & \(\times\) & \(\times\)
        & 0.8799 & \ablchange{ablworse}{+53.12} & 1.5888 & \ablchange{ablworse}{+78.92} & 0.02100 & \ablchange{ablworse}{+49.73} & 0.5802 & \ablchange{ablworse}{+32.35} & 0.09337 & \ablchange{ablworse}{+4.05} & 0.7117 & \ablchange{ablworse}{-1.19} \\
        \midrule
        \multicolumn{16}{@{}l}{\textbf{(b) SNE under contiguous band removal}} \\
        \multirow{2}{*}{\shortstack[l]{20\%}}
        & \(\checkmark\) & \(\checkmark\) & \(\checkmark\)
        & 0.5706 & \ablchange{ablbetter}{-0.70} & 0.9136 & \ablchange{ablworse}{+2.89} & 0.01395 & \ablchange{ablworse}{+0.16} & 0.4179 & \ablchange{ablbetter}{-1.74} & 0.09131 & \ablchange{ablworse}{+1.75} & 0.7153 & \ablchange{ablworse}{-0.68} \\
        & \(\times\) & \(\checkmark\) & \(\checkmark\)
        & 0.6462 & \ablchange{ablworse}{+16.09} & 0.9562 & \ablchange{ablworse}{+45.37} & 0.02489 & \ablchange{ablworse}{+24.57} & 0.7888 & \ablchange{ablworse}{+6.79} & 0.23853 & \ablchange{ablworse}{+101.34} & 0.5312 & \ablchange{ablworse}{-24.15} \\
        \cmidrule[0.3pt](lr){1-16}
        \multirow{2}{*}{\shortstack[l]{40\%}}
        & \(\checkmark\) & \(\checkmark\) & \(\checkmark\)
        & 0.5971 & \ablchange{ablworse}{+3.91} & 1.0313 & \ablchange{ablworse}{+16.14} & 0.01435 & \ablchange{ablworse}{+2.88} & 0.3708 & \ablchange{ablbetter}{-2.15} & 0.10219 & \ablchange{ablworse}{+13.88} & 0.6950 & \ablchange{ablworse}{-3.50} \\
        & \(\times\) & \(\checkmark\) & \(\checkmark\)
        & 0.8183 & \ablchange{ablworse}{+47.01} & 1.4100 & \ablchange{ablworse}{+114.37} & 0.02809 & \ablchange{ablworse}{+17.67} & 0.8430 & \ablchange{ablworse}{+28.06} & 0.24461 & \ablchange{ablworse}{+106.47} & 0.5269 & \ablchange{ablworse}{-24.76} \\
        \bottomrule
    \end{tabular}
\end{table*}

\begin{table}[!t]
    \centering
    \footnotesize
    \setlength{\tabcolsep}{1.9pt}
    \definecolor{bandbetter}{RGB}{0,125,75}
    \definecolor{bandworse}{RGB}{190,40,40}
    \newcommand{\bandchange}[2]{{\scriptsize\textcolor{#1}{(\restabsign#2\%)}}}
    \caption{Band removal results of the full \method{} model, complementing \tref{tab:ablations}b. Parentheses report changes relative to the paired baselines listed in \tref{tab:gaps-full}.}
    \label{tab:gaps}
    \begin{tabular*}{\columnwidth}{@{\extracolsep{\fill}}lcccccc@{}}
        \toprule
        Input
        & \shortstack{\(T\) MAE                                                         \\(K) \(\downarrow\)}
        & \shortstack{\(T\) MSE                                                         \\(K\(^2\)) \(\downarrow\)}
        & \shortstack{\(e\) FEM-MAE                                                     \\\(\downarrow\)}
        & \shortstack{\(e\) SAM                                                         \\(\(^\circ\)) \(\downarrow\)}
        & \shortstack{\(V\) MAE                                                         \\\(\downarrow\)}
        & \shortstack{\(V\) SSIM                                                        \\\(\uparrow\)} \\
        \midrule
        \multicolumn{7}{@{}l}{\textbf{Uniform band removal}} \\
        \multirow{2}{*}{1/2}
        & 0.5781 & 0.8931 & 0.01396 & 0.4282 & 0.09126 & 0.7180 \\
        & \bandchange{bandworse}{+0.61}
        & \bandchange{bandworse}{+0.58}
        & \bandchange{bandbetter}{-0.46}
        & \bandchange{bandbetter}{-2.30}
        & \bandchange{bandworse}{+1.70}
        & \bandchange{bandworse}{-0.31} \\
        \multirow{2}{*}{1/4}
        & 0.5864 & 0.9004 & 0.01393 & 0.4206 & 0.09333 & 0.7119 \\
        & \bandchange{bandworse}{+2.04}
        & \bandchange{bandworse}{+1.39}
        & \bandchange{bandbetter}{-0.66}
        & \bandchange{bandbetter}{-4.11}
        & \bandchange{bandworse}{+4.00}
        & \bandchange{bandworse}{-1.15} \\
        \multirow{2}{*}{1/8}
        & 0.6187 & 0.9601 & 0.01414 & 0.4091 & 0.09812 & 0.7039 \\
        & \bandchange{bandworse}{+7.67}
        & \bandchange{bandworse}{+8.12}
        & \bandchange{bandworse}{+1.16}
        & \bandchange{bandbetter}{-5.20}
        & \bandchange{bandworse}{+9.34}
        & \bandchange{bandworse}{-2.26} \\
        \midrule
        \multicolumn{7}{@{}l}{\textbf{Random band removal}} \\
        \multirow{2}{*}{20\%}
        & 0.5801 & 0.8807 & 0.01410 & 0.4378 & 0.09052 & 0.7191 \\
        & \bandchange{bandworse}{+0.96}
        & \bandchange{bandbetter}{-0.82}
        & \bandchange{bandworse}{+0.59}
        & \bandchange{bandworse}{+0.03}
        & \bandchange{bandworse}{+0.87}
        & \bandchange{bandworse}{-0.16} \\
        \multirow{2}{*}{40\%}
        & 0.5826 & 0.8772 & 0.01411 & 0.4408 & 0.09164 & 0.7159 \\
        & \bandchange{bandworse}{+1.39}
        & \bandchange{bandbetter}{-1.22}
        & \bandchange{bandworse}{+0.56}
        & \bandchange{bandworse}{+0.74}
        & \bandchange{bandworse}{+2.12}
        & \bandchange{bandworse}{-0.59} \\
        \multirow{2}{*}{60\%}
        & 0.5777 & 0.8470 & 0.01425 & 0.4442 & 0.09322 & 0.7109 \\
        & \bandchange{bandworse}{+0.54}
        & \bandchange{bandbetter}{-4.62}
        & \bandchange{bandworse}{+1.63}
        & \bandchange{bandworse}{+2.85}
        & \bandchange{bandworse}{+3.88}
        & \bandchange{bandworse}{-1.30} \\
        \bottomrule
    \end{tabular*}
\end{table}

\subsection{Spectral sampling robustness}
\label{sec:inference-with-variable-spectral-sampling}

To evaluate \method{}'s robustness to varying spectral sampling, we conduct spectral band removal experiments. We (1) randomly remove a contiguous spectral interval containing \(20\%\) or \(40\%\) of the input bands (first row of each setting in \tref{tab:ablations}b), (2) uniformly remove bands to retain every second, fourth, or eighth band, and (3) randomly remove \(20\%\), \(40\%\), or \(60\%\) of the bands (\tref{tab:gaps}), producing different band counts and wavelength distributions. For a fair comparison, each result is compared with a paired baseline that evaluates the full spectral input predictions on the same retained wavelengths. Appendix~\ref{app:spectral-sampling-and-ablation-protocols} provides the experimental protocol.

Under contiguous removal, all six TeX metrics of \method{} change by less than \(3\%\) at \(20\%\) removal, and emissivity FEM-MAE and SAM remain within \(3\%\) of their paired baselines at \(40\%\) removal. Under uniform and random removal, all six metrics change by less than \(10\%\). Even with one-eighth of the bands (a median of 19 per image), \method{} achieves lower temperature and texture MAEs than those reported for TeX-Net and TeX-UNet in \tref{tab:benchmark}. These results demonstrate \method{}'s ability to accommodate substantial changes in spectral sampling while maintaining stable recovery.

\subsection{Ablation studies}
\label{sec:ablation-studies}

To validate the key design choices, we ablate the fine stage, Renderer State, and SNE on the DARPA IH test set (\tref{tab:ablations}).

\noindent\textbf{Fine stage and Renderer State.}
We first evaluate the contributions of fine-stage refinement and Renderer State conditioning (\tref{tab:ablations}a). Using only the coarse stage increases temperature MAE by \(53.12\%\) and emissivity FEM-MAE by \(49.73\%\) relative to the full model. Retaining the fine stage but providing it only with the HSI, wavelengths, and coarse-stage estimates also degrades all six metrics. These results demonstrate the effectiveness of combining fine-stage refinement with physically informed Renderer State conditioning for accurate joint TeX recovery.

\noindent\textbf{Spectral Neighborhood Encoder.}
To evaluate the contribution of SNE's wavelength-aware spectral processing, we compare SNE with a variant that employs convolutional local aggregation over band indices while retaining global aggregation and the same MLP architecture (\tref{tab:ablations}b). At \(20\%\) contiguous band removal, SNE exhibits smaller performance changes across all six metrics relative to their paired baselines. At \(40\%\) removal, temperature MAE increases by only \(3.91\%\) with SNE, compared with \(47.01\%\) for the variant, while emissivity SAM improves by \(2.15\%\) instead of deteriorating by \(28.06\%\). These results demonstrate the importance of explicitly modeling measured wavelength geometry for robust TeX recovery under varying spectral sampling.

\begin{figure*}[thbp]
    \centering
    \includegraphics[width=\textwidth]{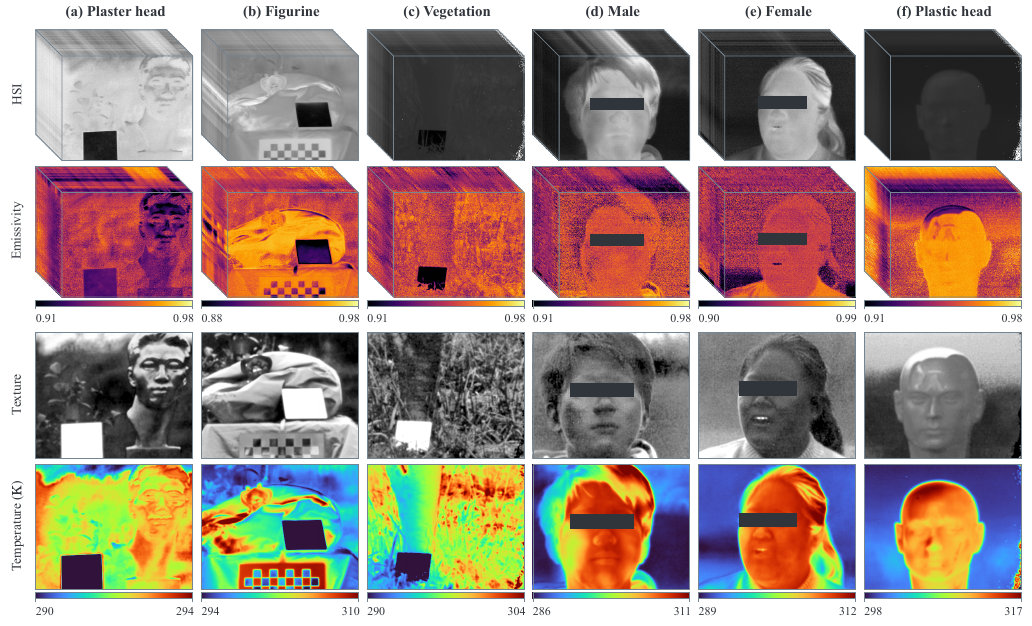}
    \caption{\textbf{FTIR scene generalization.}
        From top to bottom, each column shows the HSI input and \method{}
        recovery of emissivity, radiometric texture, and temperature.}
    \label{fig:ftir-transfer}
\end{figure*}

\begin{figure}[tbhp]
    \centering
    \includegraphics[width=\columnwidth]{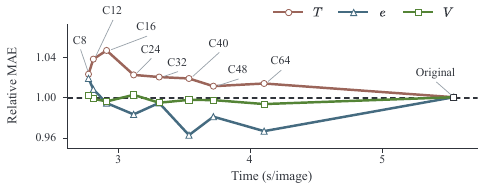}
    \caption{\textbf{Speed and accuracy of compressed \method{}.}
        Mean full-image computation time and relative MAEs on the DARPA IH test set.
        Each MAE is divided by its original-model value (dashed line, lower is better).
        Curves show \(T\) MAE, \(e\) FEM-MAE, and \(V\) MAE.
        \(C\) denotes the spectral feature width of the fine stage.
    }
    \label{fig:speed-accuracy}
\end{figure}

\subsection{Computational efficiency}
\label{sec:computational-efficiency}

\begin{table}[!t]
    \centering
    \footnotesize
    \caption{Mean full-image computation time (s) over the DARPA IH test set, with the
        stage breakdown for \method.}
    \label{tab:inference-efficiency}
    \begin{tabular}{@{}lrrrr@{}}
        \toprule
        Method   & Coarse stage & Environment & Fine stage & Total         \\
        \midrule
        \method{}   & 2.21         & 0.0515      & 3.29       & \textbf{5.55} \\
        TeX-UNet & ---          & ---         & ---        & 26.8          \\
        TeX-Net  & ---          & ---         & ---        & 6.76          \\
        \bottomrule
    \end{tabular}
\end{table}

We measure full-image computation time over the DARPA IH test set on one
NVIDIA RTX Pro 6000 GPU (\tref{tab:inference-efficiency}). \method{} takes
\(5.55\) s/image, compared with \(26.8\) for TeX-UNet and \(6.76\) for
TeX-Net. The scene-wide environment fit takes only \(0.0515\) s/image, so
its analytic computation contributes little to the total computation time.

To further reduce the cost of the fine stage, we decrease its spectral feature width
and MLP expansion ratios. The compressed
encoder learns to match the per-band and pooled features of the original fine
stage~\cite{hinton2015distillingknowledgeneuralnetwork,romero2015fitnetshintsdeepnets}
using randomly sampled spectra from 32 training scenes.

\fref{fig:speed-accuracy} shows the resulting accuracy--efficiency
tradeoff. At spectral feature width \(C=8\), full-image computation takes \(2.78\) s/image,
approximately half that of the original model, with all three MAEs within
\(2.3\%\) of their original values. Appendices~\ref{app:spectral-compression-by-feature-matching}, \ref{app:full-image-computation-timing-protocol},
and~\ref{app:fine-stage-compression-results} describe feature matching, timing protocols, and results for all feature widths.

\subsection{Cross-camera transfer to unseen objects}
\label{sec:cross-camera-transfer-to-unseen-objects}

We evaluate cross-camera transfer by directly applying the DARPA IH-trained \method{} to our FTIR acquisitions. The systems differ in acquisition principle (pushbroom~\cite{Boreman_2005} and FTIR~\cite{Lewis_1995}), spectral sampling, and scene content. \fref{fig:ftir-transfer} presents six FTIR scenes, including human faces, plastic objects, and plaster objects that are absent from the training set. Across all six scenes, the recovered radiometric texture reveals scene structure more clearly than the input HSIs, demonstrating generalization across imaging principles and unseen scene content. The blackbody results in \sref{sec:accurate-tex-recovery} further provide quantitative validation of temperature recovery on FTIR data. Appendix~\ref{app:reference-data-and-ftir-evaluation} details the acquisition and input-processing procedures.

\section{Conclusion}
\label{sec:conclusion}

We presented \method{}, a sensitivity-guided framework for joint TeX recovery from a single thermal hyperspectral image with flexible spectral sampling. Guided by the analysis of TeX degeneracy, its three-stage design integrates analytic environment estimation with learned priors, using a physically motivated Renderer State for joint refinement. Exploiting the physical properties of thermal spectra, the framework uses the wavelength-aware SNE to support robust inference across different spectral sampling configurations. Experiments demonstrate state-of-the-art TeX recovery on real and simulated data, agreement with blackbody and ECOSTRESS references, robustness to spectral band removal, and generalization across imaging principles and unseen objects. Ablation studies and spectral feature compression further establish the effectiveness and efficiency of \method{}.

\clearpage
\iftoggle{cvprfinal}{%
    \section*{Acknowledgments}
    We thank NASA/JPL for the curated ECOSTRESS spectral library,
    Wuhan University for providing hyperspectral data, and the DARPA IH program for providing the DARPA IH dataset.
}{%
    \section*{LLM Usage Statement}
}

We used OpenAI ChatGPT and Codex to assist with language editing, research-code debugging, figure preparation, discussion of experimental design and result interpretation, and refinement of research ideas and claims. We also used ChatGPT to obtain reviewer-style feedback on the manuscript. The authors reviewed the resulting material and take full responsibility for all submitted content.

    {
        \small
        \bibliographystyle{ieeenat_fullname}
        \bibliography{main}
    }

\onecolumn
\appendix

\setcounter{page}{1}
\renewcommand{\thepage}{S\arabic{page}}

\begin{center}
    {%
        \def\thanks#1{}%
        \Large\bfseries \thetitle\par
    }
    \medskip
    {\Large Supplementary Material\par}
\end{center}

\setcounter{figure}{0}
\setcounter{table}{0}
\setcounter{equation}{0}
\renewcommand{\thefigure}{S\arabic{figure}}
\renewcommand{\thetable}{S\arabic{table}}
\renewcommand{\theequation}{S\arabic{equation}}
\renewcommand{\theHfigure}{\thefigure}
\renewcommand{\theHtable}{\thetable}
\renewcommand{\theHequation}{\theequation}

\makeatletter
\renewcommand{\l@subsection}[2]{%
    \def\cvprtocentry{#1}%
    \patchcmd{\cvprtocentry}{\hskip -1em.~}{}{}{}%
    \@dottedtocline{2}{1.5em}{3em}{\cvprtocentry}{#2}}
\makeatother

\addtocontents{toc}{\protect\setcounter{tocdepth}{2}}
\tableofcontents
\clearpage

\section{Notation and terminology}
    \label{app:notation-and-terminology}
    \mbox{}\par

\section{Physical preliminaries}
    \label{app:physical-model}

\subsection{Units and their conversion}
    \label{app:radiometric-units-and-spectral-conversion}
    \mbox{}\par

\subsection{Derivation of the thermal rendering model}
    \label{app:derivation-of-the-thermal-rendering-model}

\subsection{Two-source environment model and radiometric texture}
    \label{app:two-source-environment-model-and-radiometric-texture}
    \mbox{}\par

\subsection{TeX degeneracy}
    \label{app:local-ambiguity-and-radiative-sensitivity}
    \mbox{}\par

\section{Environment estimation and Renderer State}
    \label{app:environment-estimation-and-renderer-state}

\subsection{Analytic environment estimation}
    \label{app:analytic-environment-estimation}
    \mbox{}\par

\subsection{Renderer State construction}
    \label{app:normalization-and-renderer-state}
    \mbox{}\par

\section{Network architecture and training}
    \label{app:network-architecture-and-training}

\subsection{Network architecture}
    \label{app:network-architecture}

\subsection{Spectral Neighborhood Encoder}
    \label{app:spectral-neighborhood-encoder}
    \mbox{}\par

\subsection{Training objectives and protocol}
    \label{app:training-objectives-and-protocol}

\subsection{Full-image inference}
    \label{app:full-image-inference}
    \mbox{}\par

\subsection{Model compression by feature matching}
    \label{app:spectral-compression-by-feature-matching}
    \mbox{}\par

\section{Data and evaluation protocols}
    \label{app:data-and-evaluation-protocols}

\subsection{DARPA IH benchmark and data splits}
    \label{app:ih-benchmark-and-data-splits}
    \mbox{}\par

\subsection{Baseline settings}
    \label{app:baseline-settings}

\subsection{Evaluation domains and metrics}
    \label{app:evaluation-domains-and-metrics}

\subsection{Reference data and FTIR evaluation}
    \label{app:reference-data-and-ftir-evaluation}

\subsection{Spectral sampling and ablation protocols}
    \label{app:spectral-sampling-and-ablation-protocols}

\subsection{Computation timing protocol}
    \label{app:full-image-computation-timing-protocol}
    \mbox{}\par

\clearpage
\section{Additional results}
    \label{app:additional-results}

\subsection{Blackbody capture results}
    \label{app:blackbody-capture-results}

    \setcounter{figure}{4}
    \begin{figure}[H]
        \centering
        \includegraphics[width=\textwidth]{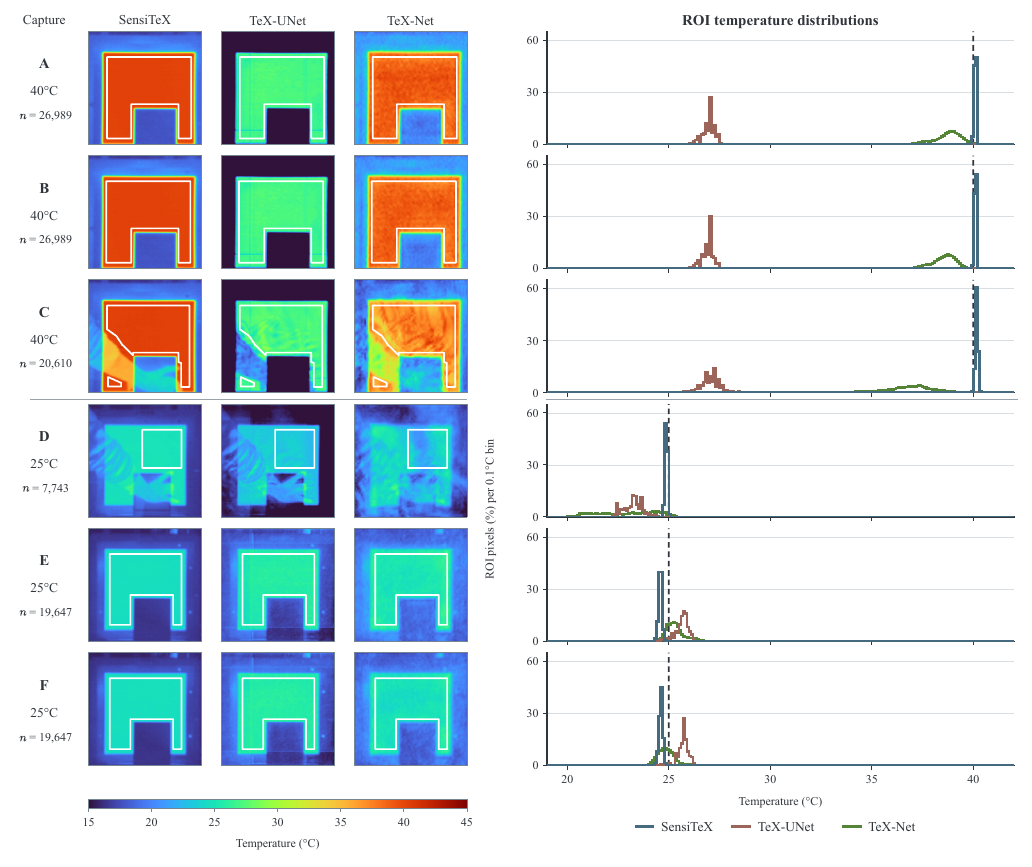}
        \caption{\textbf{Blackbody evaluation regions and temperature distributions.}
            Rows correspond to captures A--F, with nominal setpoints of
            40\,\(^\circ\)C for A--C and 25\,\(^\circ\)C for D--F.
            The first three columns show temperature maps from \method{},
            TeX-UNet, and TeX-Net.
            The right column shows temperature histograms of all ROI pixels,
            expressed as percentages in 0.1\,\(^\circ\)C bins with shared axes.
            Dashed lines indicate the nominal setpoints.}
        \label{fig:blackbody-roi}
    \end{figure}

\subsection{Complete band removal results}
    \label{app:complete-band-removal-results}
    \mbox{}\par

\subsection{Fine-stage model compression results}
    \label{app:fine-stage-compression-results}
    \mbox{}\par

\clearpage
\subsection{Spatial differences in joint TeX recovery}
    \label{app:joint-recovery-differences}

    \setcounter{figure}{5}
    \begin{figure}[H]
        \centering
        \includegraphics[width=\textwidth]{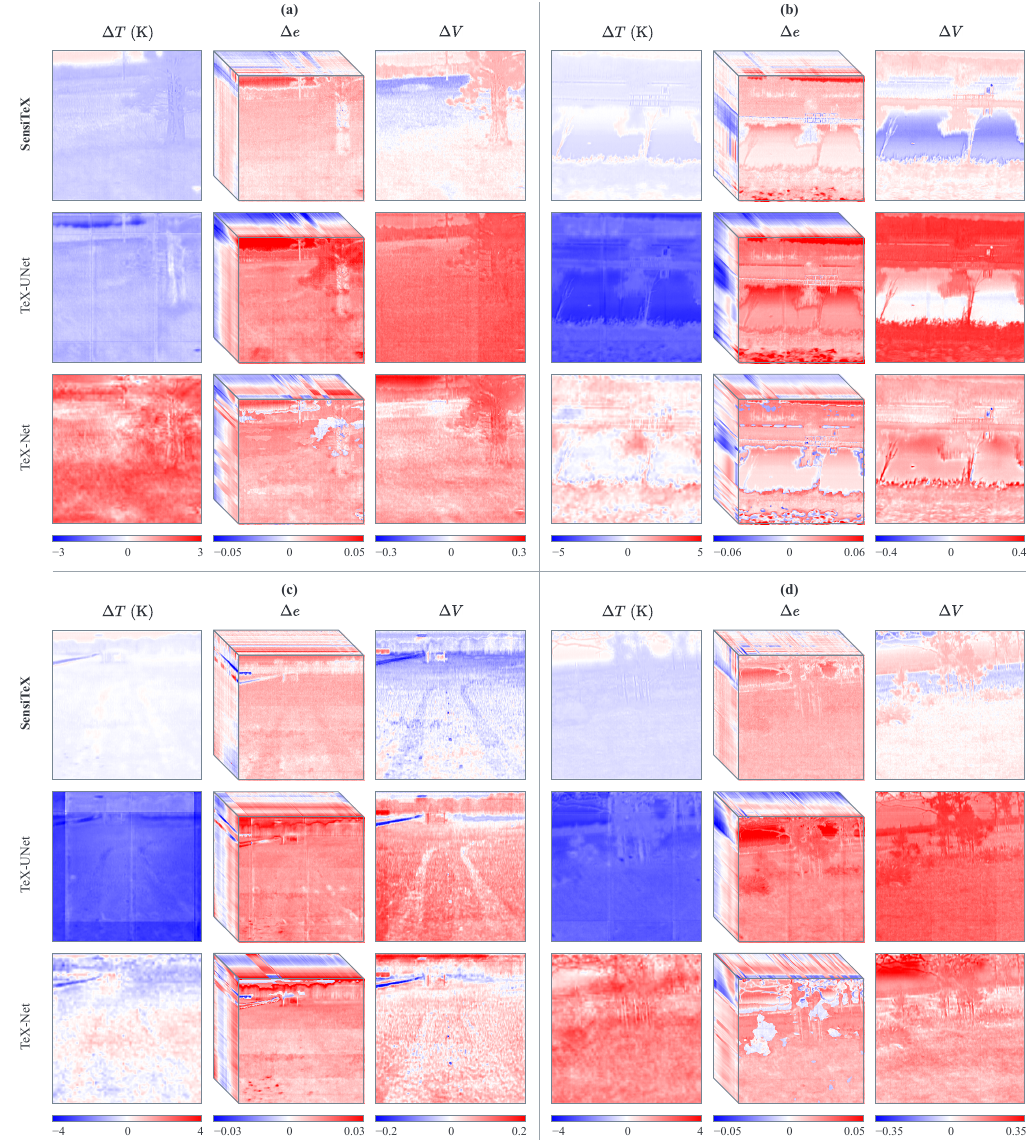}
        \caption{\textbf{Spatial differences in joint TeX recovery.}
            Signed differences are computed as prediction minus the
            reference for the four scenes in
            \fref{fig:qualitative-main}. Columns show temperature,
            emissivity, and radiometric texture differences, while
            rows compare \method{}, TeX-UNet, and TeX-Net.
            Each quantity uses a symmetric color scale within a scene.}
        \label{fig:recovery-differences}
    \end{figure}

\clearpage
\subsection{Daytime and nighttime scene recovery}
    \label{app:daytime-and-nighttime-scene-recovery}

    \setcounter{figure}{6}
    \begin{figure}[H]
        \centering
        \includegraphics[width=\textwidth]{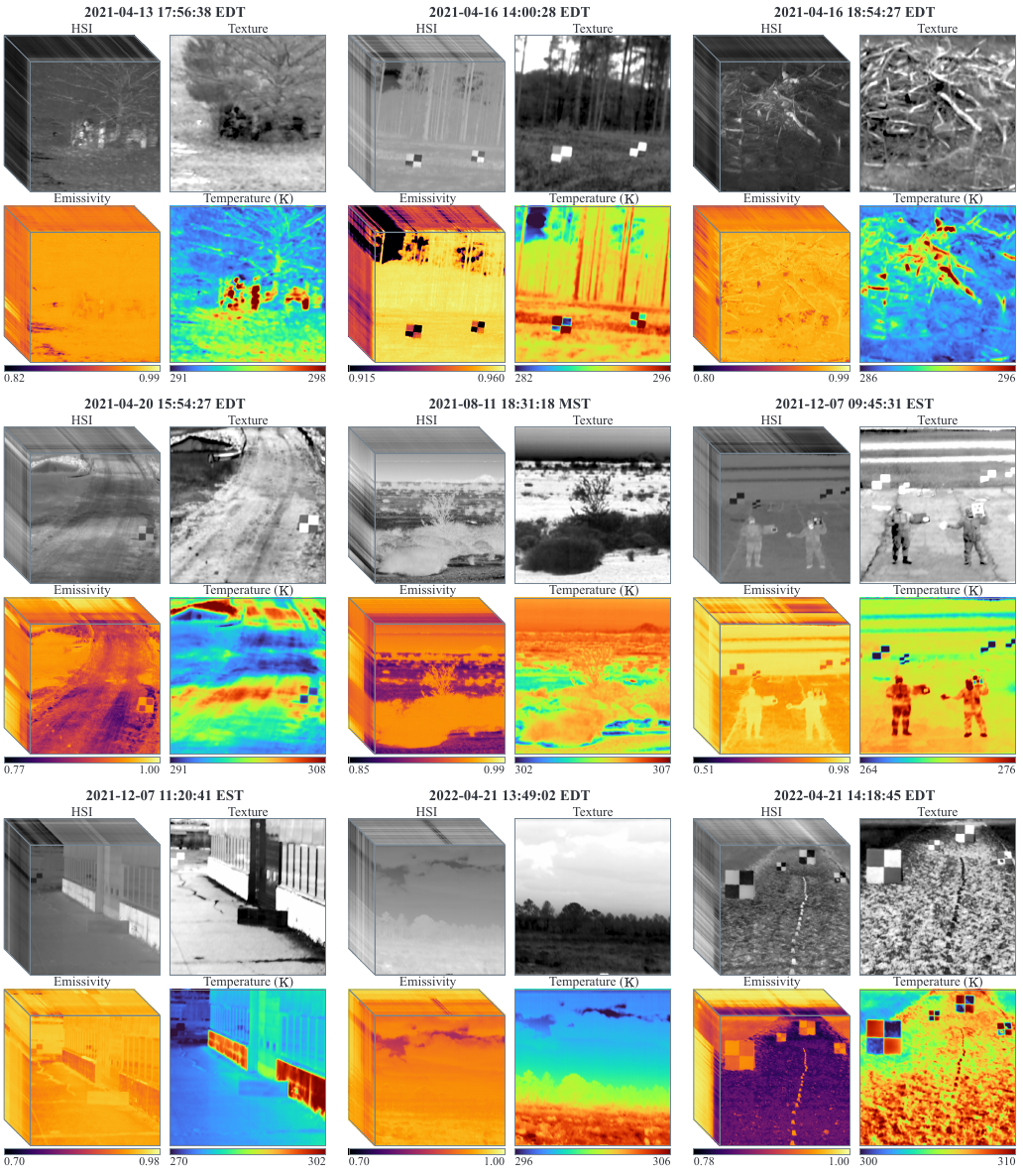}
        \caption{\textbf{Daytime scene recovery.}
            Nine acquisitions ordered chronologically from left to right,
            then top to bottom. Each example shows the HSI input and
            radiometric texture in the top row, with spectral emissivity
            and temperature below. Timestamps give local acquisition
            dates, times, and time zones.}
        \label{fig:day-scenes}
    \end{figure}

\clearpage

    \setcounter{figure}{7}
    \begin{figure}[H]
        \centering
        \includegraphics[width=\textwidth]{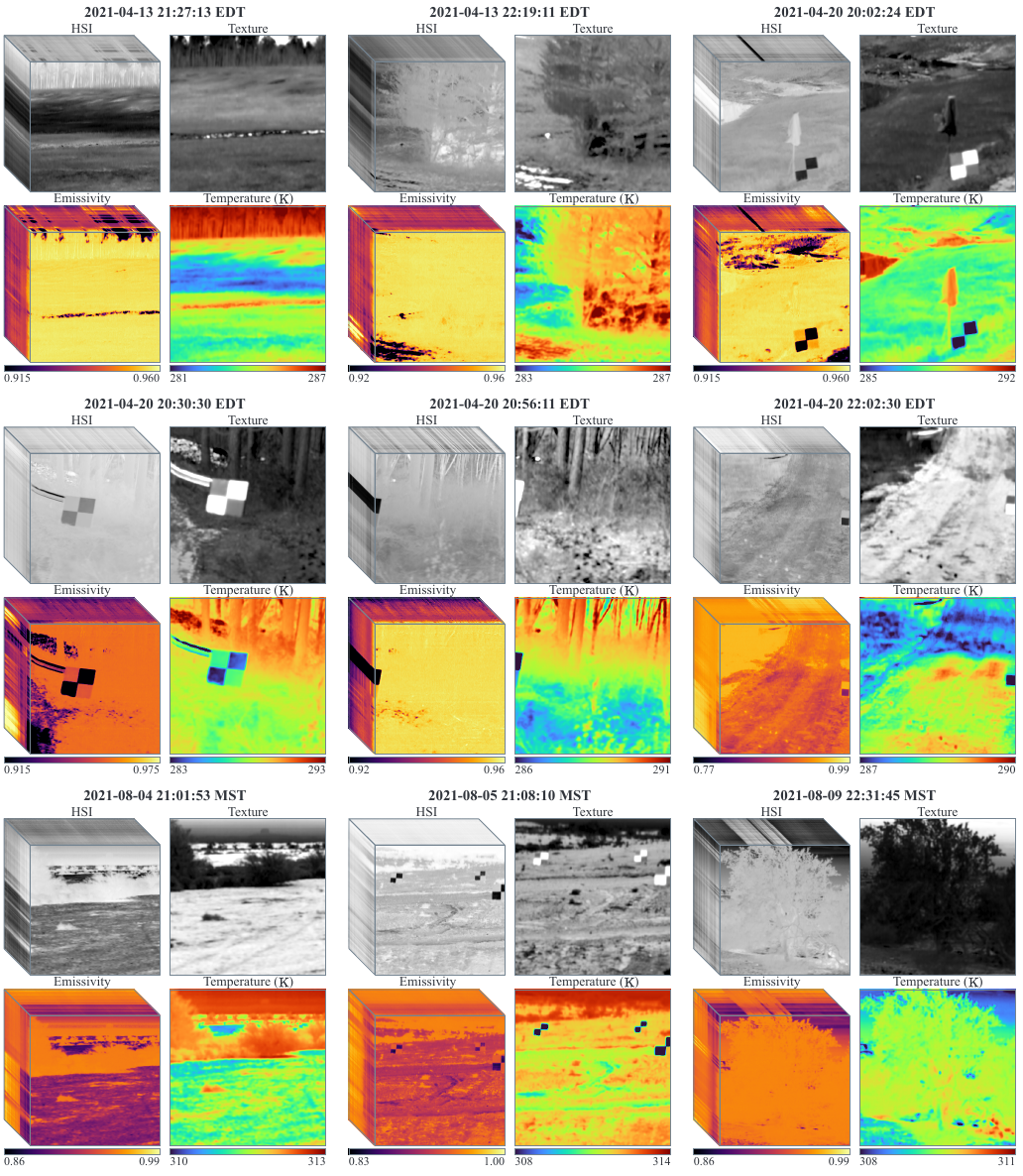}
        \caption{\textbf{Nighttime scene recovery.}
            Nine acquisitions ordered chronologically from left to right,
            then top to bottom. Panels and colorbars follow the display
            format of \fref{fig:day-scenes}.}
        \label{fig:night-scenes}
    \end{figure}

\clearpage
\subsection{Transfer to outdoor HADAR simulations}
    \label{app:transfer-to-outdoor-hadar-simulations}

    \setcounter{figure}{8}
    \begin{figure}[H]
        \centering
        \includegraphics[width=\textwidth]{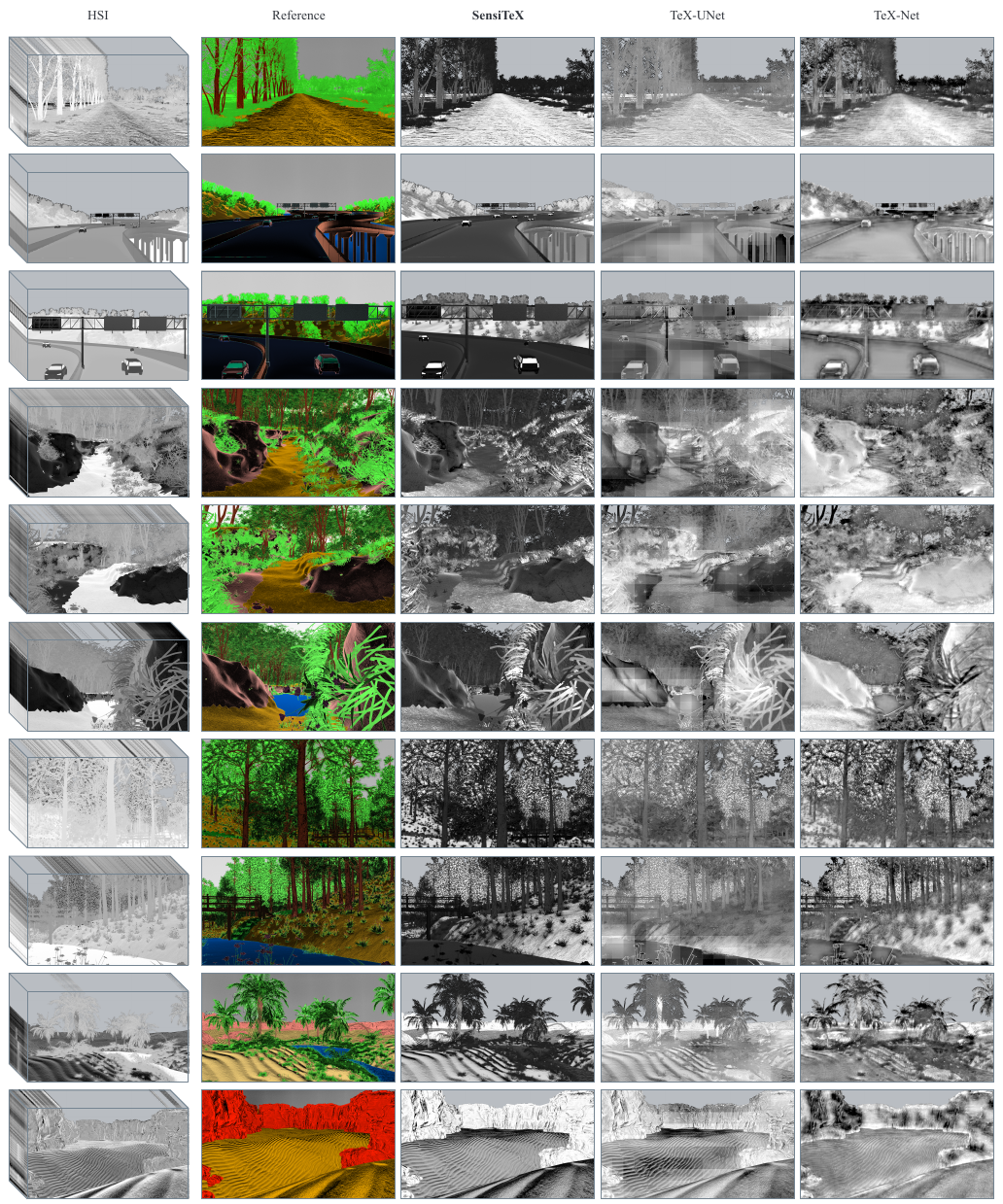}
        \caption{\textbf{Texture recovery on outdoor HADAR simulations.}
            Columns show HSI inputs, the dataset's TeX images,
            and radiometric texture from \method{}, TeX-UNet, and TeX-Net.}
        \label{fig:hadar-texture}
    \end{figure}

\clearpage
\section{Limitations}
    \label{app:limitations}

\end{document}